\documentclass[11pt]{article}
\usepackage[margin=1in]{geometry}
\usepackage{iftex}
\ifPDFTeX
  \usepackage[T1]{fontenc}
  \usepackage[utf8]{inputenc}
\fi
\usepackage{lmodern}
\usepackage{amsfonts,amssymb,amsmath,graphicx,multirow}
\usepackage[dvipsnames]{xcolor}
\usepackage[english]{babel}
\usepackage{hyperref}
\hypersetup{colorlinks=true,urlcolor=black,citecolor=blue,linkcolor=black}\hypersetup{pdftitle={From general benchmarks to domain-specific retrieval: evaluating Bilge-embedding-1B and competing models on Turkish financial legislation},pdfauthor={Mehmet Murat Huyut}}
\newcommand{\vs}[1]{\vspace{#1}}
\usepackage{etoolbox}
\AtBeginEnvironment{table}{\setlength{\tabcolsep}{3pt}\AtBeginEnvironment{tabular}{\footnotesize}}
\title{From general benchmarks to domain-specific retrieval:\\ evaluating Bilge-embedding-1B and competing models\\ on Turkish financial legislation}
\author{Mehmet Murat Huyut\thanks{Data and Analytics Group, Kuveyt T\"urk Participation Bank, Kocaeli, T\"urkiye, and \.Istanbul Bilgi University, \.Istanbul, T\"urkiye. ORCID: 0000-0003-1812-6755. E-mail: mhuyut@gmail.com. The views expressed are the author's own and do not represent those of his employers.}}
\date{December 2026}
\hypersetup{pdftitle={From general benchmarks to domain-specific retrieval: evaluating Bilge-embedding-1B and competing models on Turkish financial legislation},pdfkeywords={TR-FinReg, text embeddings, information retrieval, Turkish financial legislation, benchmark transfer, reranking}}
\begin{document}
\maketitle
\begin{abstract}
We introduce TR-FinReg, a retrieval benchmark for Turkish financial legislation. TR-FinReg contains 1305 generated questions and 5795 articles from 173 legal instruments. We compare ten embedding models and BM25 to test whether rankings on a general Turkish benchmark carry over to this domain. Qwen3-Embedding-8B scored 87.6 on article-level nDCG@10 (0--100), BM25 scored 82.7 and Bilge-embedding-1B scored 77.2. Qwen led Bilge by 10.4 points (95\% instrument-clustered interval 8.6 to 12.2), reversing their order on a developer-reported general benchmark. Bilge ranked first in a separate heading-to-body task. For document retrieval, taking the maximum article score improved Recall@1 for all ten embedding models. Reranking narrowed the range of first-stage scores from 12.5 to 4.9 points on 500 questions. In an exploratory analysis of 723 questions with uniquely aligned supporting text, 64-word windows more often overlapped the source article within a 1024-word budget, whereas whole articles more often supplied the complete supporting text for all 11 systems. For Qwen3-Embedding-8B, complete coverage rose from 88.5\% to 93.5\%. The preferred indexing unit therefore depends on what the evaluation requires a retrieved passage to contain.

\medskip\noindent\textbf{Keywords:} TR-FinReg, text embeddings, information retrieval, Turkish financial legislation, benchmark transfer, reranking
\end{abstract}
\section{Introduction}
\label{sec:intro}
Dense text embeddings are now the default first stage of retrieval-augmented generation (RAG) systems \cite{lewis2020rag,karpukhin2020dpr}. An institution that builds such a system has to choose an embedding model, and in practice the choice is made from public leaderboards: MTEB and its multilingual extension rank models by an average over many tasks \cite{muennighoff2023mteb,enevoldsen2025mmteb}, and language-specific suites do the same for Turkish \cite{baysan2025trmteb,ezerceli2026turkcolbert}. A leaderboard average is, however, a statement about the benchmark's own task mixture. BEIR showed that the ordering of retrieval models changes from one domain to another and that a lexical baseline remains hard to beat outside the training distribution \cite{thakur2021beir}; domain suites for finance and law report the same lack of transfer \cite{tang2025finmteb,butler2025mleb}.

The question is practical for Turkish financial institutions. Banks, payment institutions and capital-market intermediaries operate under a dense body of secondary legislation, and compliance, audit and legal units query it daily. These texts are long, hierarchically structured into articles, written in a formal register with heavy nominal morphology, and full of near-duplicate provisions across regulations. We focus on local models and domestic services for institutions that restrict external processing. In July 2026 the Scientific and Technological Research Council of Türkiye (T\"UB\.ITAK B\.ILGEM) released Bilge-embedding-1B, a 1.3-billion-parameter Turkish-first embedding model whose model card reports the highest mean score on the Turkish text embedding benchmark TR-TEB, ahead of multilingual models with up to ten times as many parameters\footnote{Model card of BILGEM-AI/Bilge-embedding-1B on Hugging Face (accessed 12 December 2026). The reported TR-TEB retrieval scores are reproduced in Table~\ref{tab:models}; they are the developers' figures, not ours.}. How well does that ordering describe retrieval over Turkish financial legislation?

We introduce TR-FinReg and ask five questions. RQ1: is the ordering reported on the general Turkish benchmark preserved in Turkish financial-regulation retrieval? RQ2: how does the chunking strategy (structural chunking at article boundaries versus fixed-length windows) affect retrieval, and does the effect depend on the model? RQ3: does a nominal 8192-token context window make single-vector document retrieval viable, and how does the position of the sought provision inside the document matter? RQ4: to what extent does reranking close the gap between first-stage models? RQ5: how do retrieval quality, local indexing throughput and vector storage vary across models?

We compare the same systems across retrieval units and query styles. Each question has a source article and a proposed supporting span. This allows us to separate finding the source from recovering the words that support an answer. We also examine how results change when each instrument receives equal weight and when a tokenizer cuts off the target provision.

\section{Related work}
\label{sec:related}
\textbf{Embedding benchmarks and domain transfer.} Sentence-level bi-encoders \cite{reimers2019sbert} and dense passage retrieval \cite{karpukhin2020dpr} replaced term matching as the dominant first stage, while BM25 \cite{robertson2009bm25} remained the reference baseline. MTEB \cite{muennighoff2023mteb} and MMTEB \cite{enevoldsen2025mmteb} standardised evaluation over many tasks and languages. The current generation of multilingual models covers encoder-based systems such as BGE-M3 \cite{chen2024bgem3}, multilingual E5 \cite{wang2024me5}, mGTE \cite{zhang2024mgte} and Arctic-Embed 2.0 \cite{yu2024arctic2}, and models derived from decoder language models such as Qwen3-Embedding \cite{zhang2025qwen3} and jina-embeddings-v5 \cite{akram2026jinav5}. Domain benchmarks show that general rankings are an unreliable guide: FinMTEB reports that general-purpose performance does not predict performance on financial tasks \cite{tang2025finmteb}, and FiQA has long served as the financial retrieval task inside BEIR \cite{maia2018fiqa,thakur2021beir}.

\textbf{Legal and regulatory retrieval.} Legal benchmarks have concentrated on classification and reasoning \cite{chalkidis2022lexglue,guha2023legalbench} and on case retrieval \cite{ma2021lecard,hou2025clerc}. The setting closest to ours is statutory article retrieval, introduced for French by the BSARD collection, in which a layperson's question must be matched to the statute articles that answer it \cite{louis2022bsard}. Retrieval-focused legal benchmarks followed for RAG pipelines \cite{pipitone2024legalbenchrag}, for multiple jurisdictions \cite{butler2025mleb} and for regulatory obligations in financial supervision \cite{gokhan2024rirag}. None of these includes Turkish.

\textbf{Turkish resources.} Turkish retrieval and question answering have been studied on news, microblog and encyclopaedic text \cite{toraman2022event,akyon2022automated,soygazi2021thquad,ciftci2024enrichment,budur2025conversational}. Turkish embedding benchmarks and models have appeared recently \cite{baysan2025trmteb,ezerceli2026turkcolbert,yuce2027turkishembedding}, together with a study of RAG design choices for Turkish \cite{kose2026ragturk}. In the legal domain, work has addressed court-decision outcome prediction \cite{mumcuoglu2021nlp} and domain-specific language models \cite{ozturk2026hukukbert,ugur2026mecellem}. To our knowledge there is no public Turkish test collection for retrieval over financial legislation, and no independent evaluation of Bilge-embedding-1B.

\textbf{Chunking, long documents and reranking.} The retrieval unit is a design choice: finer units can improve retrieval \cite{chen2024densex}, and long-context models allow chunk embeddings to be conditioned on the whole document \cite{gunther2024late}. Document ranking from passage scores (MaxP) is an established alternative to encoding a whole document at once \cite{dai2019deeper}. Long-context embedding models have been benchmarked on documents of several thousand tokens \cite{zhu2024longembed}, and embedding models have been shown to over-represent the beginning of long inputs \cite{coelho2024dwell}. Cross-encoder reranking of a first-stage candidate list \cite{nogueira2019passage,lin2021pretrained} is the standard second stage.

\textbf{Synthetic queries and evaluation.} Generating queries with language models is established for training \cite{bonifacio2022inpars,dai2023promptagator} and increasingly for building test collections \cite{rahmani2024synthetic}; language models are also used as relevance assessors, with known limits \cite{faggioli2023perspectives,thomas2024large}. We follow this line but separate the generating and judging model families, add a human validation sample and test robustness to unjudged relevant articles by pooling \cite{zobel1998reliable}. For significance testing we use the paired bootstrap, which is standard in retrieval evaluation \cite{sakai2006bootstrap,smucker2007comparison,efron1993bootstrap}; topic-set size and test design for retrieval experiments have also been examined in earlier work \cite{dincer2013design}.

\section{Materials and methods}
\label{sec:method}
\subsection{Corpus}
The corpus was collected on 12 December 2026 from the official legislation information system of the Presidency of the Republic of T\"urkiye (mevzuat.gov.tr), which publishes consolidated texts. We listed all laws, regulations and communiqu\'es and kept an instrument if it is one of nine parent laws or if its legal-basis article cites one of them: the Banking Law (no. 5411), the Law on Financial Leasing, Factoring, Financing and Savings Finance Companies (6361), the Bank Cards and Credit Cards Law (5464), the Capital Markets Law (6362), the Law on Payment and Securities Settlement Systems, Payment Services and Electronic Money Institutions (6493), the Central Bank Law (1211), the Law on the Protection of the Value of Turkish Currency (1567), the Personal Data Protection Law (6698) and the Law on the Prevention of Laundering Proceeds of Crime (5549). The parent law determines the domain label. Instruments with fewer than five articles were dropped. Each text was segmented into articles with a rule-based parser keyed on the ``Madde $n$'' pattern, and the article heading was stored separately. The corpus contains only public legislation; no bank or customer data was used at any stage.

Table~\ref{tab:corpus} summarises the result: 173 instruments (9 laws, 89 regulations, 75 communiqu\'es) and 5795 articles. The median article has 102 words, while the median instrument has 3560 words and the longest 83\,372; 102 instruments exceed 3000 words, which in Turkish is roughly the 8192-token limit of the long-context models.

\begin{table}[htbp]
\caption{TR-FinReg by domain. Each sampled article yielded one candidate question.}
\begin{center}
\begin{tabular}{|l|r|r|r|r|}
\hline
Domain & Instruments & Articles & Sampled articles & Accepted questions \\
\hline
Banking and non-bank finance & 73 & 2068 & 520 & 481 \\
Capital markets & 70 & 2923 & 460 & 423 \\
Payments and central bank & 18 & 533 & 280 & 248 \\
Personal data protection & 8 & 159 & 98 & 88 \\
Financial crime & 4 & 112 & 70 & 65 \\
\hline
Total & 173 & 5795 & 1428 & 1305 \\
\hline
\end{tabular}
\label{tab:corpus}
\end{center}\vs{-4mm}
\end{table}

\subsection{Questions and relevance judgments}
An article is eligible as a question source if it has between 350 and 6000 characters and is not a purpose, scope, definitions, legal-basis, entry-into-force, enforcement, repealed or amending article; 3823 articles qualify. We sampled 1428 articles with a fixed seed. Within each domain we shuffled eligible articles by instrument, pooled up to eight per instrument and shuffled the pool. If it fell short of the domain quota, the sampler drew from the remaining articles in random order until the quota or pool was exhausted. This relaxed the planned cap of eight. Seventeen instruments supplied more than eight candidates (maximum 61), and 15 supplied more than eight accepted questions (maximum 57). Each sampled article was assigned, in rotation within its domain, to one of three generators from different model families---DeepSeek-V4.1-Flash, Gemma-4-31B and Qwen3.8-Flash-Next---and to one of two styles. In the \emph{direct} style the model writes a short factual question about a rule, condition, period, ratio, authority or obligation in the article. In the \emph{scenario} style it writes the question that an employee of a bank, intermediary, payment institution or data controller would put to the compliance unit about a concrete situation, in everyday working language and without repeating the article's wording. In both styles the question must be answerable from the article alone, must be understandable without seeing it, and must not contain the name or number of the instrument or the article number. The generator also returns a short answer and a verbatim supporting span.

A question was accepted only if (i) the supporting span is found in the article (exact match or at least 80\% token overlap) and (ii) two judges from the two families other than the generator's both rate it as fully answerable from the article, understandable on its own and free of instrument identifiers. All 1428 generations were parseable; 1305 questions (91.4\%) were accepted, 94 were rejected as not fully answerable, 28 for containing an identifier and 1 as not self-contained. The two judges agreed on answerability for 95.9\% of questions (Cohen's $\kappa$ = 0.52; the low $\kappa$ reflects the strong class imbalance). The accepted set has 681 direct and 624 scenario questions with a mean length of 20.0 words and covers all 173 instruments. All language-model calls were made through a domestically hosted inference service at temperature 0.

We used the source article as the sole relevant item in the main evaluation. To check for other valid answers, we selected 200 questions in advance from the reranking sample. We pooled the top five articles from Bilge-1B, Qwen3-8B, BGE-M3 and BM25 for each question. Removing duplicates and source articles left 2131 question--article pairs. Two language models (Gemma and DeepSeek) assessed 800 pairs, one assessed two more, and 1329 remained unassessed. We counted an additional article as relevant only if both judges considered it a complete answer.

Both judges assessed every candidate for 75 questions, part of the pool for one question and no candidates jointly for 124 questions. We restricted the exploratory comparison to the 75 complete questions, the first 75 in identifier order. Separately, the author assessed a stratified sample of 100 generated questions without seeing their filter status (Section~\ref{sec:validity}).

\subsection{Retrieval units}
Six indexing configurations were built from the same texts, independently of any model. \emph{Article}: one unit per article, consisting of the instrument title, the article heading and the article body (5795 units, mean 182 words). \emph{Fixed windows}: non-overlapping windows of 64, 128, 256 and 512 words over the full instrument text, each prefixed with the instrument title (15\,761, 7901, 3974 and 2007 units). \emph{Document}: the full instrument text as a single unit, subject to the input limits described below. A final window shorter than one quarter of its nominal size was merged with the preceding window when available. Under the implemented overlap rule, a window is relevant if it contains at least half of the words of the gold article, or if at least half of the window lies inside it. Document-level retrieval is scored in two ways: with the single document vector, and with MaxP, where a document's score is the maximum score of its article vectors \cite{dai2019deeper}.

\subsection{Models}
Table~\ref{tab:models} lists the systems. All ten embedding models come from the 23-model TR-TEB table of the Bilge-embedding-1B model card (Figure~\ref{fig:trteb}a): Bilge-embedding-1B, the Qwen3-Embedding family and six open models of up to 0.7 billion parameters. The other 13 models (six of 4 to 14 billion parameters, seven smaller) were not evaluated. Bilge-embedding-1B and eight open multilingual or Turkish models were run locally from pinned repository revisions with Sentence Transformers on a single Apple M5 Max workstation (128 GB unified memory, Metal backend, half precision; half and single precision agreed to a cosine similarity of at least 0.9997 in a pilot). We accessed Qwen3-Embedding-8B and Qwen3-Reranker-8B through a domestic API. For Qwen3-Embedding-8B, the client reserved 64 of 8192 tokens and truncated input text at 8128 tokens using the Qwen3-Embedding-0.6B tokenizer without special tokens. This affected 98 of 173 whole instruments and 6 of 5795 article inputs. We could not inspect tokenization or further truncation on the server. The Qwen3 family provides a size ladder (0.6B, 4B, 8B) against which the 1.3B Bilge model can be placed. Every model was used with the query and document instructions of its own model card; no domain-specific instruction was written for any model. The lexical baseline is BM25 with lower-casing and five-character prefix truncation as a stemming surrogate for Turkish. The local reranker is BGE-reranker-v2-m3.

\subsection{Measures, hypotheses and statistics}
The primary measure is nDCG@10 \cite{jarvelin2002cumulated} at article level; secondary measures are Recall@1, @5, @10, @100 and MRR@10, and Recall@1, Recall@5 and MRR@10 for document-level retrieval. For chunking, Hit@10 is the fraction of questions with at least one relevant result among the first ten. It equals Recall@10 for a single relevant article. Multiple windows can be relevant, so the binary statistic does not measure the fraction of all relevant windows retrieved.

We recorded the hypotheses and hashed the plan before any embedding model was run on the corpus (original SHA-256 prefix \texttt{1914758d9e690588}, blinded copy \texttt{c8bd198c0643d2ca}). H1: the nDCG@10 of Bilge-embedding-1B is not lower than that of Qwen3-Embedding-8B, the direction reported on the general benchmark. H1b: Bilge-embedding-1B outperforms each of BGE-M3, multilingual-E5-large, jina-embeddings-v5-text-small and Qwen3-Embedding-0.6B. H2: article-boundary chunking yields a higher top-ten success rate (called Recall@10 in the plan) than the best fixed window size, for the majority of models. H3a: for document-level retrieval, MaxP over article vectors yields higher Recall@1 than a single document vector. H3b: single-vector effectiveness falls as the gold article lies deeper in the document, with a marked decline predicted specifically for Bilge beyond approximately 1000 words. H4: after reranking, the spread of nDCG@10 across first-stage systems is smaller than before. H5: the advantage of dense models over BM25 is larger on scenario questions than on direct questions.

Differences are tested with a paired bootstrap over questions (10\,000 resamples, fixed seed), reporting 95\% percentile intervals; as questions from the same instrument may be dependent, a cluster bootstrap over instruments is reported as a robustness check, and Holm's procedure \cite{holm1979simple} was applied separately to the four H1b comparisons and to ten comparisons with the observed leader. The latter are descriptive because the leader was selected on these data. Intervals for individual systems elsewhere are pointwise. The reranking range used 2000 paired resamples. Position, query-style and generator contrasts used 2000 draws within groups. These shorter runs depart from the planned 10\,000 draws. A pilot gate preceded the full run: 11 systems had to run end to end on 100 questions and 1000 articles, and BM25 had to exceed a Recall@10 of 0.30 (it reached 0.96). Reranking was applied to the top 20 articles of every first-stage system for a stratified random subsample of 500 questions fixed in advance; each distinct question--article pair was scored once, with article text truncated to 512 words.

\subsection{Departures from the plan and supplementary analyses}
The original plan is unchanged. The review copy masks the author name. Its hash identifies the file but does not independently establish its date. The supporting-text filter operationalized presence as exact matching or at least 80\% token overlap. The sampler relaxed the instrument cap as described above. The plan required a window to cover at least half of the source article. The implementation also credited windows with at least half their own words in the article. We report both rules to show how this change affects H2. Rank correlations, the restriction to completely judged pools and word-budget analyses are exploratory. The heading experiment uses unique headings of at least three words.

For the budget analysis we take the longest ranked prefix that fits 1024 whitespace-delimited words, counting titles each time and stopping before the first overflow, including at rank one. This removes an exception in the original scoring code that admitted an oversized first result. We score both overlap and complete coverage of the generator's supporting text. We locate the exact word sequence within the source article and require a unique match. The union of retrieved word positions in the source instrument must cover every position in that span. A match across adjacent windows counts even if the windows arrive out of order.

Additional sensitivity analyses use 10\,000 bootstrap draws of 173 instruments with replacement (seed 20261215). For cluster analyses, each draw retains all questions of each sampled instrument and the same draw is used across systems. For H2 we reselect the best of four window sizes within each draw. For H1 we compare question weighting with equal instrument weights and weights $\min(n_d,8)$ for instrument $d$ with $n_d$ accepted questions. The last estimand is the expected mean under random capping after acceptance. It cannot recreate the planned sampling process.

\begin{table}[htbp]
\caption{Retrieval systems. Token limits are nominal. For Qwen3-8B the client applied an 8128-token limit before transmission. TR-TEB scores come from the Bilge model card. Throughput refers to local article indexing.}
\begin{center}
\begin{tabular}{|l|r|r|r|l|r|r|}
\hline
System & Parameters (M) & Dimension & Token limit & Hosting & TR-TEB & Tokens/s \\
\hline
Bilge-embedding-1B & 1300 & 2048 & 8192 & local & 60.86 & 5726 \\
Qwen3-Embedding-8B & 7570 & 4096 & 8192 & domestic API & 59.62 & -- \\
Qwen3-Embedding-4B & 4022 & 2560 & 8192 & local & 57.88 & 1689 \\
Qwen3-Embedding-0.6B & 596 & 1024 & 8192 & local & 50.81 & 12\,707 \\
BGE-M3 & 568 & 1024 & 8192 & local & 59.30 & 29\,735 \\
Arctic-Embed-L-v2.0 & 568 & 1024 & 8192 & local & 56.78 & 25\,151 \\
jina-embeddings-v5-text-small & 677 & 1024 & 8192 & local & 60.01 & 8338 \\
multilingual-E5-large & 560 & 1024 & 512 & local & 58.57 & 36\,209 \\
Turkish-E5-large & 560 & 1024 & 512 & local & 54.10 & 37\,538 \\
GTE-multilingual-base & 305 & 768 & 8192 & local & 55.44 & 69\,735 \\
BM25 & -- & -- & -- & local & -- & -- \\
\hline
\end{tabular}
\label{tab:models}
\end{center}\vs{-4mm}
\end{table}

\section{Results}
\label{sec:results}
\subsection{Article-level retrieval and transfer from the general benchmark}
Table~\ref{tab:main} gives article-level effectiveness for all 11 systems on the 1305 questions. Qwen3-Embedding-8B is the most effective system with an nDCG@10 of 87.6, followed by Qwen3-Embedding-4B (86.9); GTE-multilingual-base is last (76.0). The difference between the best system and each other system is significant after Holm correction for 9 of the 10 other systems. BM25 ranks 6 of 11 with 82.7: 5 of the 10 embedding models do not reach the lexical baseline. Recall@100 is at least 98.3\% for every system, so the differences lie in how high the gold article is ranked, not in whether it is found.

\begin{table}[htbp]
\caption{Article-level retrieval on TR-FinReg (1305 questions, 5795 articles; all values $\times$100). The 95\% interval is a bootstrap percentile interval over questions.}
\begin{center}
\begin{tabular}{|l|c|c|c|c|c|c|}
\hline
System & nDCG@10 [95\% CI] & MRR@10 & Recall@1 & Recall@5 & Recall@10 & Recall@100 \\
\hline
Qwen3-Embedding-8B & 87.6 [86.3, 88.9] & 84.4 & 76.0 & 95.2 & 97.2 & 99.7 \\
Qwen3-Embedding-4B & 86.9 [85.6, 88.3] & 83.6 & 75.2 & 94.4 & 97.1 & 99.8 \\
jina-embeddings-v5-text-small & 85.5 [84.1, 86.9] & 81.9 & 73.1 & 93.9 & 96.7 & 99.8 \\
Arctic-Embed-L-v2.0 & 84.0 [82.5, 85.5] & 80.0 & 70.8 & 92.3 & 96.4 & 99.8 \\
Turkish-E5-large & 82.9 [81.4, 84.4] & 78.8 & 68.7 & 91.8 & 95.5 & 99.5 \\
BM25 & 82.7 [81.1, 84.3] & 79.0 & 70.7 & 90.4 & 93.9 & 98.7 \\
BGE-M3 & 81.3 [79.6, 82.9] & 77.1 & 67.4 & 90.1 & 94.1 & 99.5 \\
multilingual-E5-large & 81.2 [79.6, 82.8] & 77.1 & 68.0 & 89.0 & 94.3 & 99.0 \\
Bilge-embedding-1B & 77.2 [75.3, 79.0] & 72.8 & 62.8 & 85.8 & 90.7 & 98.6 \\
Qwen3-Embedding-0.6B & 76.0 [74.2, 77.9] & 71.3 & 61.0 & 85.9 & 90.7 & 98.3 \\
GTE-multilingual-base & 76.0 [74.2, 77.8] & 71.5 & 61.5 & 85.3 & 90.0 & 98.5 \\
\hline
\end{tabular}
\label{tab:main}
\end{center}\vs{-4mm}
\end{table}

\textbf{H1.} Bilge-embedding-1B reaches an nDCG@10 of 77.2 against 87.6 for Qwen3-Embedding-8B, a difference of $-$10.4 points (95\% CI [-12.0, -8.9]; cluster bootstrap over instruments [-12.2, -8.6]). The interval lies entirely below zero, so H1 is rejected: the direction reported on the general benchmark, where Bilge-embedding-1B is ahead of Qwen3-Embedding-8B on retrieval, is reversed in this domain. Placed on the Qwen3 size ladder (0.6B: 76.0; 4B: 86.9; 8B: 87.6), Bilge-embedding-1B falls between the 0.6B and 4B models. With equal instrument weights the difference was $-10.31$ points (95\% cluster interval $[-12.21,-8.42]$) and with capped weights it was $-9.80$ $[-11.62,-8.01]$. Under equal instrument weights Bilge trailed in all five domains, with differences from $-25.82$ in financial crime (only four instruments) to $-5.74$ in personal data protection.

\textbf{H1b.} Against the four multilingual models of at most about one billion parameters, Bilge-embedding-1B differs by $-$4.1 points from BGE-M3 (Holm-adjusted $p$ $<$ 0.001), $-$4.0 points from multilingual-E5-large (Holm-adjusted $p$ $<$ 0.001), $-$8.3 points from jina-embeddings-v5-text-small (Holm-adjusted $p$ $<$ 0.001), and +1.2 points from Qwen3-Embedding-0.6B (Holm-adjusted $p$ = 0.230). H1b is not supported for any of the four comparisons.

\begin{figure}[htbp]
\begin{center}
\includegraphics[width=15cm]{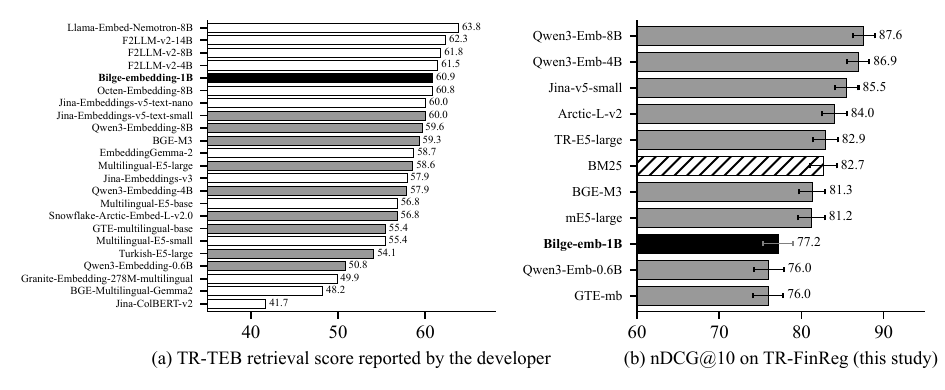}
\caption{(a) All 23 models. Developer-reported TR-TEB retrieval scores (grey: evaluated here; black: Bilge-embedding-1B; white: not evaluated). (b) nDCG@10 on TR-FinReg with 95\% bootstrap intervals (hatched: BM25).}
\label{fig:trteb}
\end{center}\vs{-4mm}
\end{figure}

\textbf{RQ1.} For the 10 models that have a reported TR-TEB retrieval score, Figure~\ref{fig:trteb} sets that score beside nDCG@10 on TR-FinReg. The rank correlation is Kendall's $\tau$ = 0.24 ($p$ = 0.381; Spearman's $\rho$ = 0.35). These ten selected models give little precision for estimating rank association. The result does not establish that the benchmarks are unrelated. Among the ten, Bilge moves from first to eighth and Qwen3-4B from sixth to second. Including BM25 places Bilge ninth on TR-FinReg.

\subsection{Query style and the lexical baseline (H5)}
BM25 is strong on direct questions (nDCG@10 89.9) and much weaker on scenario questions (74.8), which were written without reusing the article's wording. Averaged over the embedding models, the dense advantage over BM25 is $-$4.4 points on direct questions and +3.1 points on scenario questions; the difference between the two is +7.5 points (95\% CI [4.4, 10.4]). The instrument-clustered interval is [4.17, 10.84]. Giving each represented instrument equal weight within each style yields $-5.90$ and $+2.91$ points, respectively (170 and 167 instruments). These contrasts support H5 for the generated questions.

The scenario prompt explicitly discouraged reuse of legal wording. The mean share of distinct lowercased question words present in the article body was 64.9\% for direct questions and 38.1\% for scenarios (Unicode word tokens, no stemming). Different articles received the two prompts. The contrast therefore combines differences in vocabulary, content and style.

\subsection{Chunking (H2)}
The planned half-article rule leaves 758, 337, 58 and zero questions without any eligible window at widths 64, 128, 256 and 512. Counting such questions as misses, articles outperform the best fixed width for all 11 systems. For Qwen3-8B, Hit@10 is 97.2 for articles and 38.2, 65.7, 85.0 and 89.4 for the four widths. The low score at width 64 partly reflects a structural limit on recall.

Under the broader overlap rule (Table~\ref{tab:chunk}), articles lead for 10 of 11 systems. Bilge scores 90.7 for articles and 91.0 for 64-word windows. The paired cluster interval for the article advantage over the best width excludes zero in the positive direction for nine systems, including Qwen3-8B [0.65, 3.60], but includes zero for Bilge [$-2.10$, 1.50] and BGE-M3 [$-0.16$, 3.60]. The majority prediction of H2 holds under both definitions. The size of the advantage depends heavily on the definition.

Ten articles and ten windows consume different amounts of context. At a fixed word budget, 64-word windows have the highest overlap rate in every system. A window can meet this criterion by returning a different clause of the same article. We therefore test whether the retrieved text also includes the supporting words.

\begin{table}[htbp]
\caption{Source overlap under the implemented rule (1305 questions, percentages). Art. denotes whole articles. Bold marks the best score in each block.}
\begin{center}
\footnotesize
\begin{tabular}{|l|c|c|c|c|c|c|c|c|c|c|}
\hline
 & \multicolumn{5}{c|}{Hit@10} & \multicolumn{5}{c|}{Hit rate within 1024 words} \\
\hline
System & Art. & 64 & 128 & 256 & 512 & Art. & 64 & 128 & 256 & 512 \\
\hline
Qwen3-8B & \textbf{97.2} & 95.2 & 91.5 & 89.7 & 89.7 & 93.3 & \textbf{96.2} & 89.5 & 76.5 & 50.7 \\
Qwen3-4B & \textbf{97.1} & 94.7 & 92.4 & 90.3 & 91.0 & 91.5 & \textbf{95.8} & 89.3 & 77.8 & 50.2 \\
Jina-v5-small & \textbf{96.7} & 92.4 & 89.3 & 89.0 & 85.4 & 90.0 & \textbf{93.6} & 85.9 & 73.8 & 47.4 \\
Arctic-L-v2 & \textbf{96.4} & 93.0 & 89.3 & 89.6 & 88.7 & 88.7 & \textbf{94.2} & 86.6 & 76.4 & 52.7 \\
TR-E5-large & \textbf{95.5} & 93.5 & 90.5 & 90.3 & 78.5 & 90.3 & \textbf{94.9} & 88.8 & 77.7 & 46.3 \\
BM25 & \textbf{93.9} & 90.9 & 86.4 & 86.1 & 88.3 & 86.7 & \textbf{92.1} & 83.8 & 74.6 & 57.1 \\
BGE-M3 & \textbf{94.1} & 92.4 & 88.2 & 84.6 & 84.3 & 87.0 & \textbf{93.9} & 84.1 & 68.5 & 46.8 \\
mE5-large & \textbf{94.3} & 91.0 & 88.9 & 88.4 & 78.4 & 87.7 & \textbf{93.3} & 86.1 & 73.5 & 44.0 \\
Bilge-1B & 90.7 & \textbf{91.0} & 88.2 & 82.4 & 79.8 & 85.6 & \textbf{92.0} & 85.4 & 67.8 & 40.6 \\
Qwen3-0.6B & \textbf{90.7} & 85.0 & 80.2 & 79.7 & 81.5 & 82.5 & \textbf{87.4} & 76.2 & 61.1 & 41.5 \\
GTE-mb & \textbf{90.0} & 85.4 & 83.8 & 81.7 & 78.1 & 83.1 & \textbf{87.8} & 79.9 & 64.1 & 36.9 \\
\hline
\end{tabular}
\label{tab:chunk}
\end{center}\vs{-4mm}
\end{table}

\paragraph{Complete supporting text.}
We could uniquely align the supporting span for 723 of 1305 questions (55.4\%). On this same subset, the preferred unit changes in every system when the criterion changes from source overlap to complete coverage (Table~\ref{tab:evidence}). For Qwen3-8B, windows lead by 3.18 points on overlap, but articles lead by 4.98 points on complete coverage. Seven of eleven pointwise intervals for the latter contrast exclude zero. For Bilge the estimate is small and uncertain.

\begin{table}[htbp]
\centering
\caption{Matched questions under a strict 1024-word budget ($n=723$). The article score is identical for both criteria. The difference is article minus 64-word window coverage of the complete span, in points, with a 95\% instrument-clustered interval.}
\label{tab:evidence}
\vspace{5pt}\small\setlength{\tabcolsep}{5pt}\renewcommand{\arraystretch}{1.12}
\begin{tabular}{lrrrc}
\hline
System & Article & 64 overlap & 64 complete & Difference [95\% CI] \\
\hline
Qwen3-8B & 93.50 & 96.68 & 88.52 & $+4.98~[2.36,7.70]$ \\
Qwen3-4B & 91.29 & 96.40 & 87.97 & $+3.32~[0.71,6.04]$ \\
Jina-v5-small & 90.04 & 94.05 & 83.68 & $+6.36~[3.06,9.76]$ \\
Arctic-L-v2 & 88.66 & 95.44 & 86.45 & $+2.21~[-0.56,4.99]$ \\
TR-E5-large & 90.59 & 95.02 & 87.41 & $+3.18~[0.72,5.71]$ \\
BM25 & 85.48 & 92.39 & 81.19 & $+4.29~[1.46,7.13]$ \\
BGE-M3 & 87.83 & 94.05 & 85.06 & $+2.77~[-0.13,5.78]$ \\
mE5-large & 87.28 & 93.22 & 84.51 & $+2.77~[-0.78,6.38]$ \\
Bilge-1B & 86.86 & 92.67 & 85.89 & $+0.97~[-2.03,3.96]$ \\
Qwen3-0.6B & 83.13 & 88.38 & 75.80 & $+7.33~[3.81,10.86]$ \\
GTE-mb & 83.96 & 88.38 & 78.56 & $+5.39~[2.18,8.70]$ \\
\hline
\end{tabular}
\end{table}

For Qwen3-8B the complete coverage rates at 128, 256 and 512 words were 86.45\%, 77.32\% and 50.35\%, respectively. Titles count against the budget, so two nominally 512-word windows typically exceed it.

The other 582 questions had no unique exact alignment under this rule. Excluding them may favour short or literal spans. A generator may quote more than an answer requires, and a different provision may also suffice. Coverage thus measures access to a specific passage. Answer correctness would require a separate evaluation.

\subsection{Document-level retrieval and position (H3)}
MaxP improves document Recall@1 for all ten embedding models (Table~\ref{tab:doc}), supporting H3a. Qwen3-8B rises from 64.0 to 86.1. BM25 also benefits from taking the maximum article score instead of scoring the entire instrument. BM25 uses the full text without an embedding token limit.

\begin{figure}[htbp]
\begin{center}
\includegraphics[width=15cm]{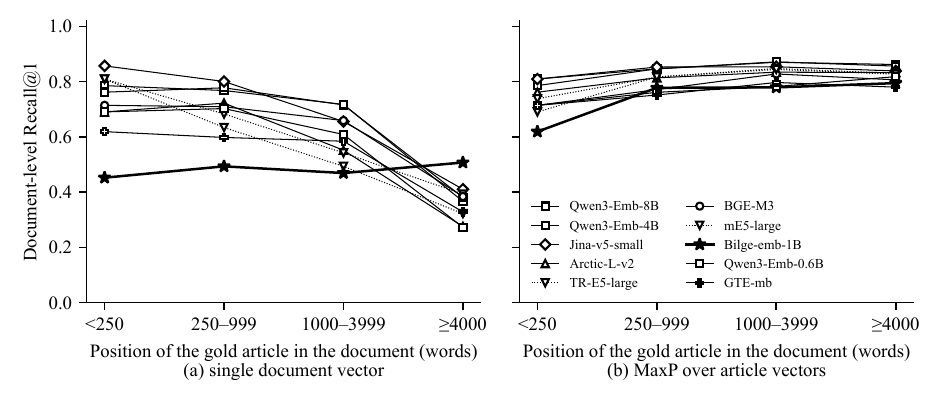}
\caption{Document-level Recall@1 by the position of the gold article inside the instrument. Questions/instruments from left to right: 42/36, 306/124, 616/143 and 341/68. An instrument may occur in several bins. Dotted lines: models with a 512-token input limit.}
\label{fig:pos}
\end{center}\vs{-4mm}
\end{figure}

Figure~\ref{fig:pos} groups questions by the starting word of the target article. All ten embedding models have lower Recall@1 estimates for the 957 questions starting at or beyond word offset 1000 than for the 348 earlier questions. Qwen3-8B falls from 78.6 in the first 250 words to 36.7 at offsets of 4000 or more. The late-minus-early instrument-clustered intervals lie below zero for nine models, including Qwen3-8B $[-24.57,-10.85]$. The data do not support the prediction for Bilge. Recall@1 is 48.9 before offset 1000 and 48.3 thereafter (difference $-0.6$, 95\% CI $[-6.8,5.7]$). The clustered interval for Bilge is $[-7.96,6.70]$. H3b therefore receives partial support.

\paragraph{Visibility of the target article.}
For nine local models we replayed tokenization with the pinned tokenizer files, document prefixes and right truncation at each configured limit. We compared the last retained character with the first and last words of the source article. This estimates input visibility, without observing model attention or the API's internal tokenization (Table~\ref{tab:vis}). Qwen3-4B retrieves 77.6\% of early and 76.8\% of late targets when the entire article fits. Arctic still shows a 17.5-point gap. A document can still rank first when its target article is absent because other passages identify the instrument. The visible subset changes with the tokenizer and instrument length. This comparison cannot identify a causal effect of position.

\begin{table}[htbp]
\caption{Document-level retrieval ($\times$100): whole-instrument scoring against MaxP over articles. $\Delta$: MaxP minus single vector in Recall@1 with 95\% paired bootstrap interval.}
\begin{center}
\begin{tabular}{|l|c|c|c|c|c|}
\hline
 & \multicolumn{2}{c|}{Whole text} & \multicolumn{2}{c|}{MaxP} & \\
\hline
System & Recall@1 & MRR@10 & Recall@1 & MRR@10 & $\Delta$ Recall@1 [95\% CI] \\
\hline
Qwen3-Embedding-8B & 64.0 & 74.6 & 86.1 & 91.7 & +22.1 [19.2, 24.8] \\
Qwen3-Embedding-4B & 64.4 & 74.6 & 85.9 & 91.4 & +21.5 [18.6, 24.2] \\
jina-embeddings-v5-text-small & 63.2 & 73.4 & 84.8 & 90.7 & +21.6 [18.9, 24.4] \\
Arctic-Embed-L-v2.0 & 52.4 & 64.9 & 82.7 & 89.6 & +30.3 [27.3, 33.3] \\
Turkish-E5-large & 54.5 & 65.8 & 83.1 & 89.7 & +28.6 [25.4, 31.6] \\
BM25 & 48.7 & 60.5 & 80.5 & 87.1 & +31.7 [29.0, 34.6] \\
BGE-M3 & 60.1 & 70.5 & 80.5 & 87.8 & +20.5 [17.4, 23.4] \\
multilingual-E5-large & 49.2 & 61.5 & 83.0 & 89.3 & +33.8 [30.7, 36.8] \\
Bilge-embedding-1B & 48.4 & 60.2 & 77.8 & 85.3 & +29.3 [26.4, 32.3] \\
Qwen3-Embedding-0.6B & 54.6 & 66.3 & 78.5 & 86.1 & +23.9 [20.8, 27.0] \\
GTE-multilingual-base & 52.2 & 64.0 & 77.9 & 85.9 & +25.7 [22.8, 28.8] \\
\hline
\end{tabular}
\label{tab:doc}
\end{center}\vs{-4mm}
\end{table}

\begin{table}[htbp]
\centering
\caption{Estimated article visibility for single-vector retrieval. The first three columns count questions by coverage of the target article. The last two give Recall@1 (\%) for fully visible articles before and from word offset 1000. Both E5 models have only nine fully visible targets, all early.}
\label{tab:vis}
\vspace{5pt}\small\setlength{\tabcolsep}{5pt}\renewcommand{\arraystretch}{1.12}
\begin{tabular}{lrrrrr}
\hline
Model & Full & Partial & Outside & Early & Late\\
\hline
Qwen3-4B &827&33&445&77.6&76.8\\
Qwen3-0.6B &827&33&445&70.1&66.4\\
Jina-v5-small &827&33&445&80.7&69.7\\
Arctic-L-v2 &1010&15&280&71.8&54.4\\
BGE-M3 &1010&15&280&71.0&66.5\\
GTE-mb &1010&15&280&60.1&58.3\\
Bilge-1B &1102&13&190&48.9&49.7\\
TR-E5-large &9&33&1263&88.9&--\\
mE5-large &9&33&1263&100.0&--\\
\hline
\end{tabular}
\end{table}

\subsection{Reranking (H4)}
Table~\ref{tab:rerank} reports nDCG@10 before and after reranking the top 20 articles on the 500-question subsample. With Qwen3-Reranker-8B, the range between the best and the worst first-stage system shrinks from 12.5 to 4.9 points (change $-$7.6, 95\% CI [-10.2, -4.8]) and the standard deviation across systems from 4.1 to 1.5. H4 is supported: reranking compresses the differences between first-stage systems. Reranking improves 11 of the 11 systems; the gain is largest for GTE-multilingual-base (+16.3 points) and smallest for Qwen3-Embedding-8B (+6.9). The much smaller local reranker BGE-reranker-v2-m3 changes the range from 12.5 to 5.0 points (95\% CI of the change [-10.4, -4.9]) and improves 11 systems. For a single relevant article, mean reranked nDCG@10 equals Recall@20 times mean reranked nDCG@10 conditional on the article entering the candidate list (both on a 0--1 scale). With the Qwen reranker, conditional scores vary only from 96.5 to 96.9 on the 100-point scale. Candidate recall ranges from 92.8 to 98.2. This explains why a stronger reranker leaves some first-stage differences intact.

\begin{table}[htbp]
\caption{First-stage and reranked nDCG@10, candidate Recall@20 and conditional Qwen reranker score (500 questions, all scaled by 100). RR denotes reranking.}
\begin{center}
\vspace{5pt}\small\setlength{\tabcolsep}{5pt}\renewcommand{\arraystretch}{1.12}
\begin{tabular}{lrrrrr}
\hline
First stage & Initial & R@20 & Qwen RR & Conditional & BGE RR \\
\hline
Qwen3-Embedding-8B & 87.7 & 97.8 & 94.6 & 96.74 & 94.3 \\
Qwen3-Embedding-4B & 86.8 & 97.6 & 94.3 & 96.64 & 94.0 \\
jina-embeddings-v5-text-small & 86.1 & 97.8 & 94.6 & 96.68 & 94.2 \\
Arctic-Embed-L-v2.0 & 83.6 & 98.2 & 94.8 & 96.54 & 94.8 \\
Turkish-E5-large & 82.3 & 97.4 & 94.2 & 96.75 & 94.1 \\
BM25 & 84.6 & 96.6 & 93.3 & 96.55 & 92.9 \\
BGE-M3 & 81.5 & 96.2 & 93.1 & 96.82 & 92.9 \\
multilingual-E5-large & 80.2 & 96.0 & 92.9 & 96.81 & 92.9 \\
Bilge-embedding-1B & 76.5 & 92.8 & 89.9 & 96.83 & 89.8 \\
Qwen3-Embedding-0.6B & 77.5 & 94.8 & 91.7 & 96.72 & 91.5 \\
GTE-multilingual-base & 75.1 & 94.4 & 91.4 & 96.87 & 91.3 \\
\hline
Range & 12.5 & 5.4 & 4.9 & 0.32 & 5.0 \\
\hline
\end{tabular}
\label{tab:rerank}
\end{center}\vs{-4mm}
\end{table}

\subsection{Indexing throughput and storage (RQ5)}
Token counts differ across tokenizers. On the same 5795 articles, local encoding rates in articles per second were 204.39 for GTE, 142.21 for Turkish-E5, 137.18 for multilingual-E5, 87.15 for BGE-M3, 73.72 for Arctic, 25.56 for Qwen3-0.6B, 22.57 for Bilge, 16.81 for Jina and 3.40 for Qwen3-4B. The trade-off is clear for Jina and Qwen3-4B: the latter gains 1.4 nDCG points but indexes about one fifth as many articles per second. Storing 5795 single-precision vectors requires about 24, 47 or 95 MB at 1024, 2048 or 4096 dimensions, excluding index overhead. These measurements do not cover interactive latency, reranking cost or API charges.

\subsection{Validity checks}
\label{sec:validity}
\textbf{Human validation.} The author coded 100 questions blind to their filter status: 80 accepted and 20 rejected by the automatic filter. Of the accepted questions, 70 (87.5\%; 95\% Wilson interval 78.5--93.1) met all three criteria: fully answered by the source article, understandable on their own, and free of the instrument name or article number. The source article answered 74 fully, 5 partly and 1 not at all; 4 questions were not self-contained (an unnamed board, institution or regulation) and none named the instrument. The filter is stricter than the author on answerability: of the 15 questions it rejected as unanswerable, the author coded 6 as fully and 9 as partly answered, and 2 of the 4 name-filter rejections as naming the instrument. On this stratified sample the filter and the author agree on 84.0\% of the questions ($\kappa$ = 0.53). On the 70 accepted questions meeting all three criteria, Qwen3-8B scored 91.2, BM25 82.3 and Bilge 76.5. The Bilge minus Qwen gap was $-14.7$ points. This small, single-author check is consistent with rejection of H1 but cannot establish that annotation errors affect systems equally.

\textbf{Additional relevant articles.} Among 795 candidate pairs for 75 fully assessed questions, both judges accepted 28 additional articles across 16 questions. Agreement on whether a pair fully answered the question was 96.1\% ($\kappa=0.63$). Kendall's $\tau$ between the 11 system rankings before and after expanding the judgments was 0.93. The Bilge minus Qwen3-8B difference in nDCG@10 changed from $-10.05$ to $-8.98$ points on these same questions. The incomplete pool and the depth-five cutoff limit this check. The 75 questions may differ from the remaining 125, and the pool can miss relevant results at ranks six through ten.

\textbf{Generator effects.} Effectiveness differs by the model that wrote the question: BM25 scores 89.6 on DeepSeek questions and 71.9 on Gemma questions, which paraphrase more. The system ordering is nevertheless stable across generators (Kendall's $\tau$ with the overall ordering between 0.75 and 0.82). For Qwen embedding models the margin over the other embedding models is +2.7 points on Qwen-written questions and +2.2 on the rest (difference +0.5, 95\% CI [-1.1, 2.1]). 

\textbf{A task without language-model queries.} As an exploratory check we used 2132 article headings that are unique in the corpus as queries and the article bodies, without headings, as the collection. The ordering of systems on this task correlates with the main ordering at Kendall's $\tau$ = 0.42; the best system is Bilge-embedding-1B (nDCG@10 66.4) and BM25 scores 52.8. 

\textbf{Domains.} The ordering is also stable across the five domains ($\tau$ between 0.64 and 0.89); questions on laws are harder than questions on regulations and communiqu\'es for every system (Qwen3-Embedding-8B: 81.2 against 88.8 and 87.4). 

\section{Discussion}
\label{sec:discussion}
The most informative counterexample to a simple model ranking comes from the same corpus. Bilge ranked eighth among ten embeddings on generated questions and first when a heading served as the query and the index contained article bodies. The second task changes both the query and the indexed text. The reversal between Bilge and Qwen3-8B relative to TR-TEB is clear for the tested protocol, but its cause cannot be assigned to the financial domain alone. A controlled comparison would hold the index fixed and collect several query forms for each provision.

BM25 exceeded five embedding models on the main task. Lexical retrieval has also proved competitive across domains \cite{thakur2021beir} and in French statutory retrieval \cite{louis2022bsard}. The measured vocabulary overlap helps explain why a baseline that scored 89.9 on direct questions fell to 74.8 on scenarios. Whether compliance staff show a comparable shift remains open.

The choice of retrieval unit depends on the intended use. A search interface can open the full provision around a short match. A system that forwards only the retrieved fragments to a generator may omit an exception or a qualifying condition. Our coverage analysis distinguishes these situations and suggests a further experiment: retrieve short windows, expand each to its parent article, then measure coverage and answer accuracy under the same budget. For whole instruments, truncation accounts for a plausible part of the depth pattern. The differences among fully visible targets also motivate testing position sensitivity directly \cite{coelho2024dwell,zhu2024longembed}.

On the same 500 questions the gap between Qwen3-8B and BM25 fell from 3.1 to 1.3 points after Qwen reranking. This makes a lexical first stage worth evaluating where index construction is costly. The remaining gap does not establish equivalence. A deployment comparison would need to measure query latency and the cost of scoring 20 candidates under realistic load.

\textbf{Limitations.} Synthetic questions target one article at a time. Real requests can leave institutions unnamed, cross several provisions or require historical versions. The collection covers one snapshot and excludes circulars and board decisions. Independent domain specialists could reassess the proposed spans and supply questions without seeing the source wording. We could not audit training overlap or pin the API model revision. Local throughput reflects one hardware configuration. The models were used with their default instructions; instruction tuning or fine-tuning on legal text may change the ordering, and the Bilge model card itself gives a legislation-specific query instruction as an example, which we did not use in the confirmatory analysis. In an exploratory run outside the preregistration, that instruction changed the nDCG@10 of Bilge-embedding-1B from 77.2 to 74.5 (difference $-$2.7, 95\% CI [-3.3, -2.1]), so this alternative did not improve the score. 

\section{Conclusion}
\label{sec:conclusion}
TR-FinReg shows how the retrieval task changes the interpretation of a model comparison. Qwen3-8B had the highest point estimate on generated questions, while Bilge led on heading queries. The main model gap persisted after reweighting instruments. A second choice concerns the evidence a user receives. Short windows located source articles frequently under a fixed budget, but whole articles more often included the complete aligned passage in the exploratory subset. Evaluations of regulatory search should report both retrieval and evidence coverage, then test whether the delivered text supports correct answers to practitioner questions.
\section*{Declaration of generative AI and AI-assisted technologies}
The author designed the study. Language models generated and assessed questions as described in the methods. AI tools also assisted with coding, statistical checks, manuscript preparation and revision. The author is responsible for the interpretation and content.

\section*{Data availability statement}
The analysis package is available from the author on request. It includes the evaluation texts, questions, judgments, rankings, reranking scores, analysis code and a blinded copy of the plan. Separate SHA-256 digests identify the original and blinded plans. Stored token boundaries allow the visibility analysis to run offline. Regenerating those boundaries requires the specified tokenizer revisions. Model weights are excluded.

\section*{Funding}
This research did not receive any specific grant from funding agencies in the public, commercial, or not-for-profit sectors.

\section*{Conflict of interest}
The author is employed by a participation bank that is subject to the legislation used as the corpus of this study, and lectures at a university. The author has no affiliation with the developers of any evaluated model and received no support from them. No bank or customer data was used.


\begin{thebibliography}{99}
\bibitem{lewis2020rag} Lewis P, Perez E, Piktus A, Petroni F, Karpukhin V et al. Retrieval-Augmented Generation for Knowledge-Intensive NLP Tasks. In: Advances in Neural Information Processing Systems 33 (NeurIPS 2020); Online; 2020. pp. 9459-9474.
\bibitem{karpukhin2020dpr} Karpukhin V, Oguz B, Min S, Lewis P, Wu L et al. Dense Passage Retrieval for Open-Domain Question Answering. In: Proceedings of the 2020 Conference on Empirical Methods in Natural Language Processing (EMNLP); Online; 2020. pp. 6769-6781. doi: 10.18653/v1/2020.emnlp-main.550
\bibitem{muennighoff2023mteb} Muennighoff N, Tazi N, Magne L, Reimers N. MTEB: Massive Text Embedding Benchmark. In: Proceedings of the 17th Conference of the European Chapter of the Association for Computational Linguistics; Dubrovnik, Croatia; 2023. pp. 2014-2037. doi: 10.18653/v1/2023.eacl-main.148
\bibitem{enevoldsen2025mmteb} Enevoldsen K, Chung I, Kerboua I, Kardos M, Mathur A et al. MMTEB: Massive Multilingual Text Embedding Benchmark. In: International Conference on Learning Representations (ICLR 2025); Singapore; 2025.
\bibitem{baysan2025trmteb} Baysan MS, Gungor T. TR-MTEB: A Comprehensive Benchmark and Embedding Model Suite for Turkish Sentence Representations. In: Findings of the Association for Computational Linguistics: EMNLP 2025; Suzhou, China; 2025. pp. 8867-8887. doi: 10.18653/v1/2025.findings-emnlp.471
\bibitem{ezerceli2026turkcolbert} Ezerceli \"{O}, El Hussieni M, Ta\c{s} S, Bayraktar R, Terzio\u{g}lu FB et al. TurkColBERT: A Benchmark of Dense and Late-Interaction Models for Turkish Information Retrieval. Procedia Computer Science 2026; 275: 393-400. doi: 10.1016/j.procs.2026.01.048
\bibitem{thakur2021beir} Thakur N, Reimers N, R\"{u}ckl\'{e} A, Srivastava A, Gurevych I. BEIR: A Heterogeneous Benchmark for Zero-shot Evaluation of Information Retrieval Models. In: Proceedings of the Neural Information Processing Systems Track on Datasets and Benchmarks 1 (NeurIPS Datasets and Benchmarks 2021); Online; 2021.
\bibitem{tang2025finmteb} Tang Y, Yang Y. FinMTEB: Finance Massive Text Embedding Benchmark. In: Proceedings of the 2025 Conference on Empirical Methods in Natural Language Processing; Suzhou, China; 2025. pp. 3620-3638. doi: 10.18653/v1/2025.emnlp-main.179
\bibitem{butler2025mleb} Butler U, Butler AR, Malec AL. The Massive Legal Embedding Benchmark (MLEB). arXiv preprint arXiv:2510.19365, 2025.
\bibitem{reimers2019sbert} Reimers N, Gurevych I. Sentence-BERT: Sentence Embeddings using Siamese BERT-Networks. In: Proceedings of the 2019 Conference on Empirical Methods in Natural Language Processing and the 9th International Joint Conference on Natural Language Processing (EMNLP-IJCNLP); Hong Kong, China; 2019. pp. 3980-3990. doi: 10.18653/v1/D19-1410
\bibitem{robertson2009bm25} Robertson S, Zaragoza H. The Probabilistic Relevance Framework: BM25 and Beyond. Foundations and Trends in Information Retrieval 2009; 3: 333-389. doi: 10.1561/1500000019
\bibitem{chen2024bgem3} Chen J, Xiao S, Zhang P, Luo K, Lian D et al. M3-Embedding: Multi-Linguality, Multi-Functionality, Multi-Granularity Text Embeddings Through Self-Knowledge Distillation. In: Findings of the Association for Computational Linguistics ACL 2024; Bangkok, Thailand; 2024. pp. 2318-2335. doi: 10.18653/v1/2024.findings-acl.137
\bibitem{wang2024me5} Wang L, Yang N, Huang X, Yang L, Majumder R et al. Multilingual E5 Text Embeddings: A Technical Report. arXiv preprint arXiv:2402.05672, 2024.
\bibitem{zhang2024mgte} Zhang X, Zhang Y, Long D, Xie W, Dai Z et al. mGTE: Generalized Long-Context Text Representation and Reranking Models for Multilingual Text Retrieval. In: Proceedings of the 2024 Conference on Empirical Methods in Natural Language Processing: Industry Track; Miami, FL, USA; 2024. pp. 1393-1412. doi: 10.18653/v1/2024.emnlp-industry.103
\bibitem{yu2024arctic2} Yu P, Merrick L, Nuti G, Campos D. Arctic-Embed 2.0: Multilingual Retrieval Without Compromise. arXiv preprint arXiv:2412.04506, 2024.
\bibitem{zhang2025qwen3} Zhang Y, Li M, Long D, Zhang X, Lin H et al. Qwen3 Embedding: Advancing Text Embedding and Reranking Through Foundation Models. arXiv preprint arXiv:2506.05176, 2025.
\bibitem{akram2026jinav5} Akram MK, Sturua S, Havriushenko N, Herreros Q, G\"{u}nther M et al. jina-embeddings-v5-text: Task-Targeted Embedding Distillation. arXiv preprint arXiv:2602.15547, 2026.
\bibitem{maia2018fiqa} Maia M, Handschuh S, Freitas A, Davis B, McDermott R et al. WWW'18 Open Challenge: Financial Opinion Mining and Question Answering. In: Companion Proceedings of The Web Conference 2018 (WWW '18); Lyon, France; 2018. pp. 1941-1942. doi: 10.1145/3184558.3192301
\bibitem{chalkidis2022lexglue} Chalkidis I, Jana A, Hartung D, Bommarito M, Androutsopoulos I et al. LexGLUE: A Benchmark Dataset for Legal Language Understanding in English. In: Proceedings of the 60th Annual Meeting of the Association for Computational Linguistics (Volume 1: Long Papers); Dublin, Ireland; 2022. pp. 4310-4330. doi: 10.18653/v1/2022.acl-long.297
\bibitem{guha2023legalbench} Guha N, Nyarko J, Ho D, R\'{e} C, Chilton A et al. LegalBench: A Collaboratively Built Benchmark for Measuring Legal Reasoning in Large Language Models. In: Advances in Neural Information Processing Systems 36; New Orleans, LA, USA; 2023. pp. 44123-44279. doi: 10.52202/075280-1915
\bibitem{ma2021lecard} Ma Y, Shao Y, Wu Y, Liu Y, Zhang R et al. LeCaRD: A Legal Case Retrieval Dataset for Chinese Law System. In: Proceedings of the 44th International ACM SIGIR Conference on Research and Development in Information Retrieval; Online; 2021. pp. 2342-2348. doi: 10.1145/3404835.3463250
\bibitem{hou2025clerc} Hou AB, Weller O, Qin G, Yang E, Lawrie D et al. CLERC: A Dataset for U. S. Legal Case Retrieval and Retrieval-Augmented Analysis Generation. In: Findings of the Association for Computational Linguistics: NAACL 2025; Albuquerque, NM, USA; 2025. pp. 7898-7913. doi: 10.18653/v1/2025.findings-naacl.441
\bibitem{louis2022bsard} Louis A, Spanakis G. A Statutory Article Retrieval Dataset in French. In: Proceedings of the 60th Annual Meeting of the Association for Computational Linguistics (Volume 1: Long Papers); Dublin, Ireland; 2022. pp. 6789-6803. doi: 10.18653/v1/2022.acl-long.468
\bibitem{pipitone2024legalbenchrag} Pipitone N, Houir Alami G. LegalBench-RAG: A Benchmark for Retrieval-Augmented Generation in the Legal Domain. arXiv preprint arXiv:2408.10343, 2024.
\bibitem{gokhan2024rirag} Gokhan T, Wang K, Gurevych I, Briscoe T. RIRAG: Regulatory Information Retrieval and Answer Generation. arXiv preprint arXiv:2409.05677, 2024.
\bibitem{toraman2022event} Toraman \c{C}. Event-related microblog retrieval in Turkish. Turkish Journal of Electrical Engineering and Computer Sciences 2022; 30 (3): 1067-1083. doi: 10.55730/1300-0632.3827
\bibitem{akyon2022automated} Aky\"{o}n F\c{C}, \c{C}avu\c{s}o\u{g}lu ADE, Cengiz C, Alt{\i}nu\c{c} SO, Temizel A. Automated question generation and question answering from Turkish texts. Turkish Journal of Electrical Engineering and Computer Sciences 2022; 30 (5): 1931-1940. doi: 10.55730/1300-0632.3914
\bibitem{soygazi2021thquad} Soygazi F, Ciftci O, Kok U, Cengiz S. THQuAD: Turkish Historic Question Answering Dataset for Reading Comprehension. In: 2021 6th International Conference on Computer Science and Engineering (UBMK); Ankara, T\"{u}rkiye; 2021. pp. 215-220. doi: 10.1109/UBMK52708.2021.9559013
\bibitem{ciftci2024enrichment} \c{C}ift\c{c}i O, Soygazi F, Tekir S. Enrichment of Turkish question answering systems using knowledge graphs. Turkish Journal of Electrical Engineering and Computer Sciences 2024; 32 (4): 516-533. doi: 10.55730/1300-0632.4085
\bibitem{budur2025conversational} Budur E, G\"{u}ng\"{o}r T. Conversational open-domain question answering for resource-constrained languages. Turkish Journal of Electrical Engineering and Computer Sciences 2025; 33 (2): 203-223. doi: 10.55730/1300-0632.4122
\bibitem{yuce2027turkishembedding} Yuce MK, Kesgin HT, Alkurdi B, Amasyali MF. Training a Turkish text embedding model with synthetic retrieval data and weighted contrastive learning. Information Sciences 2027; 767: 124479. doi: 10.1016/j.ins.2026.124479
\bibitem{kose2026ragturk} K\"{o}se SK, Baytekin MC, Akta\c{s} B, G\"{o}r\"{u}r BK, Munis EA et al. RAGTurk: Best Practices for Retrieval Augmented Generation in Turkish. In: Proceedings of the Second Workshop Natural Language Processing for Turkic Languages (SIGTURK 2026); Rabat, Morocco; 2026. pp. 179-196. doi: 10.18653/v1/2026.sigturk-1.15
\bibitem{mumcuoglu2021nlp} Mumcuo\u{g}lu E, \"{O}zt\"{u}rk CE, Ozaktas HM, Ko\c{c} A. Natural language processing in law: Prediction of outcomes in the higher courts of Turkey. Information Processing \& Management 2021; 58 (5): 102684. doi: 10.1016/j.ipm.2021.102684
\bibitem{ozturk2026hukukbert} \"{O}zt\"{u}rk MU, T\"{u}rko\u{g}lu T, Buz-Yalug B. HukukBERT: Domain-Specific Language Model for Turkish Law. Journal of Computational Law and Legal Technology 2026; None: 1-15. doi: 10.47852/bonviewJCLLT620210346
\bibitem{ugur2026mecellem} U\u{g}ur \"{O}, G\"{o}ksu M, \c{C}imen M, Y{\i}lmaz M, \c{S}avirdi E et al. Mecellem Models: Turkish Models Trained from Scratch and Continually Pre-trained for the Legal Domain. arXiv preprint arXiv:2601.16018, 2026.
\bibitem{chen2024densex} Chen T, Wang H, Chen S, Yu W, Ma K et al. Dense X Retrieval: What Retrieval Granularity Should We Use?. In: Proceedings of the 2024 Conference on Empirical Methods in Natural Language Processing; Miami, FL, USA; 2024. pp. 15159-15177. doi: 10.18653/v1/2024.emnlp-main.845
\bibitem{gunther2024late} G\"{u}nther M, Mohr I, Williams DJ, Wang B, Xiao H. Late Chunking: Contextual Chunk Embeddings Using Long-Context Embedding Models. arXiv preprint arXiv:2409.04701, 2024.
\bibitem{dai2019deeper} Dai Z, Callan J. Deeper Text Understanding for IR with Contextual Neural Language Modeling. In: Proceedings of the 42nd International ACM SIGIR Conference on Research and Development in Information Retrieval; Paris, France; 2019. pp. 985-988. doi: 10.1145/3331184.3331303
\bibitem{zhu2024longembed} Zhu D, Wang L, Yang N, Song Y, Wu W et al. LongEmbed: Extending Embedding Models for Long Context Retrieval. In: Proceedings of the 2024 Conference on Empirical Methods in Natural Language Processing; Miami, FL, USA; 2024. pp. 802-816. doi: 10.18653/v1/2024.emnlp-main.47
\bibitem{coelho2024dwell} Coelho J, Martins B, Magalhaes J, Callan J, Xiong C. Dwell in the Beginning: How Language Models Embed Long Documents for Dense Retrieval. In: Proceedings of the 62nd Annual Meeting of the Association for Computational Linguistics (Volume 2: Short Papers); Bangkok, Thailand; 2024. pp. 370-377. doi: 10.18653/v1/2024.acl-short.35
\bibitem{nogueira2019passage} Nogueira R, Cho K. Passage Re-ranking with BERT. arXiv preprint arXiv:1901.04085, 2019.
\bibitem{lin2021pretrained} Lin J, Nogueira R, Yates A. Pretrained Transformers for Text Ranking: BERT and Beyond. San Rafael, CA, USA: Morgan \& Claypool, 2021. doi: 10.1007/978-3-031-02181-7
\bibitem{bonifacio2022inpars} Bonifacio L, Abonizio H, Fadaee M, Nogueira R. InPars: Unsupervised Dataset Generation for Information Retrieval. In: Proceedings of the 45th International ACM SIGIR Conference on Research and Development in Information Retrieval; Madrid, Spain; 2022. pp. 2387-2392. doi: 10.1145/3477495.3531863
\bibitem{dai2023promptagator} Dai Z, Zhao VY, Ma J, Luan Y, Ni J et al. Promptagator: Few-shot Dense Retrieval From 8 Examples. In: International Conference on Learning Representations (ICLR 2023); Kigali, Rwanda; 2023.
\bibitem{rahmani2024synthetic} Rahmani HA, Craswell N, Yilmaz E, Mitra B, Campos D. Synthetic Test Collections for Retrieval Evaluation. In: Proceedings of the 47th International ACM SIGIR Conference on Research and Development in Information Retrieval; Washington, DC, USA; 2024. pp. 2647-2651. doi: 10.1145/3626772.3657942
\bibitem{faggioli2023perspectives} Faggioli G, Dietz L, Clarke CLA, Demartini G, Hagen M et al. Perspectives on Large Language Models for Relevance Judgment. In: Proceedings of the 2023 ACM SIGIR International Conference on Theory of Information Retrieval; Taipei, Taiwan; 2023. pp. 39-50. doi: 10.1145/3578337.3605136
\bibitem{thomas2024large} Thomas P, Spielman S, Craswell N, Mitra B. Large Language Models can Accurately Predict Searcher Preferences. In: Proceedings of the 47th International ACM SIGIR Conference on Research and Development in Information Retrieval; Washington, DC, USA; 2024. pp. 1930-1940. doi: 10.1145/3626772.3657707
\bibitem{zobel1998reliable} Zobel J. How reliable are the results of large-scale information retrieval experiments?. In: Proceedings of the 21st annual international ACM SIGIR conference on Research and development in information retrieval; Melbourne, Australia; 1998. pp. 307-314. doi: 10.1145/290941.291014
\bibitem{sakai2006bootstrap} Sakai T. Evaluating evaluation metrics based on the bootstrap. In: Proceedings of the 29th annual international ACM SIGIR conference on Research and development in information retrieval; Seattle, WA, USA; 2006. pp. 525-532. doi: 10.1145/1148170.1148261
\bibitem{smucker2007comparison} Smucker MD, Allan J, Carterette B. A comparison of statistical significance tests for information retrieval evaluation. In: Proceedings of the sixteenth ACM conference on Conference on information and knowledge management; Lisbon, Portugal; 2007. pp. 623-632. doi: 10.1145/1321440.1321528
\bibitem{efron1993bootstrap} Efron B, Tibshirani RJ. An Introduction to the Bootstrap. New York, NY, USA: Chapman \& Hall, 1993. doi: 10.1007/978-1-4899-4541-9
\bibitem{dincer2013design} Din\c{c}er BT. Design of information retrieval experiments: the sufficient topic set size for providing an adequate level of confidence. Turkish Journal of Electrical Engineering and Computer Sciences 2013; 21: 2218-2232. doi: 10.3906/elk-1203-20
\bibitem{jarvelin2002cumulated} J\"{a}rvelin K, Kek\"{a}l\"{a}inen J. Cumulated gain-based evaluation of IR techniques. ACM Transactions on Information Systems 2002; 20 (4): 422-446. doi: 10.1145/582415.582418
\bibitem{holm1979simple} Holm S. A Simple Sequentially Rejective Multiple Test Procedure. Scandinavian Journal of Statistics 1979; 6: 65-70.
\end{thebibliography}
\end{document}